\documentclass[conference]{IEEEtran}
\IEEEoverridecommandlockouts
\usepackage{cite}
\usepackage{amsmath,amssymb,amsfonts}
\usepackage{algorithmic}
\usepackage{graphicx}
\usepackage{textcomp}
\usepackage{booktabs}
\usepackage{xcolor}
\def\BibTeX{{\rm B\kern-.05em{\sc i\kern-.025em b}\kern-.08em
    T\kern-.1667em\lower.7ex\hbox{E}\kern-.125emX}}

\begin{document}

\title{İz-Hizalı Etkileşim Modellemesi ile Grup Aktivitesi Tanıma\\
{Track-Aligned Interaction Modeling for Group Activity Recognition}
}

\author{
    \IEEEauthorblockN{Amirreza M. Shebly, Doruk Oner}
    \IEEEauthorblockA{Computer Engineering, Bilkent University\\
    Ankara, Turkey\\
    Email: \{amirreza, doruk.oner\}@bilkent.edu.tr}
}

\IEEEpubid{\makebox[\columnwidth]{\textbf{979-8-3195-1046-4/26/\$31.00 ©2026 IEEE}\hfill} \hspace{\columnsep}\makebox[\columnwidth]{}}

\maketitle
\renewcommand{\abstractname}{Özetçe}
\begin{abstract}
Grup aktivitelerinin videolarda anlaşılması, bireysel eylemler ve bu eylemler arasındaki zamansal bağlamsal ilişkiler üzerinde akıl yürütmeyi gerektirir. Bağlam-duyarlı bir etkileşim modelleme yaklaşımı sunuyoruz; bu yaklaşım, her klibi zamansal olarak tutarlı kişi yörüngeleri olarak temsil eder ve düğümlerin kişilere, kenarların ise mekânsal ve hareket ilişkilerini kodladığı dinamik bir grafik oluşturur. Grafik, ardışık mesaj geçirme aşamalarıyla iyileştirilir ve elde edilen kişi durumları, klip düzeyinde bir temsil elde etmek için yinelemeli modelleme ile zaman boyunca yayılır. Ayrıca, bireysel eylemler için iz-hizalı dizi denetimi sunuyoruz; bu kapsamda yardımcı etiketler, klip boyunca kişi yörüngeleri üzerine uygulanır. Bu denetim, rol temsillerini stabilize eder ve etkileşim çıkarımını iyileştirir. Yöntem, karşılaştırma veri kümelerinde güçlü performans elde ederek dinamik etkileşim modelleme ve zamansal olarak tutarlı denetimin önemini vurgular.

\end{abstract}

\renewcommand{\IEEEkeywordsname}{Anahtar Kelimeler}

\renewcommand{\abstractname}{Abstract}
\begin{abstract}
Understanding group activities in video requires reasoning about individual actions and their contextual relationships over time. We present a context-aware interaction modeling approach that represents each clip as temporally consistent person trajectories and constructs a dynamic graph where nodes correspond to persons and edges encode spatial and motion relations. The graph is refined through stacked message-passing stages, and the resulting person states are propagated over time using recurrent modeling to obtain a clip-level representation. In addition, we introduce track-aligned sequence supervision for individual actions, where auxiliary labels are applied along person trajectories across the clip. This supervision stabilizes role representations and improves interaction reasoning. The method achieves strong performance on benchmark datasets, highlighting the importance of dynamic interaction modeling and temporally consistent supervision.

\end{abstract}

\renewcommand{\IEEEkeywordsname}{Keywords}

\section{Introduction}

Group activity recognition (GAR) aims to infer the collective behavior of multiple people in a video\cite{yuan2021spatio, gavrilyuk2020actor, azar2019convolutional}.
This problem arises in applications such as sports analysis, surveillance, and social scene understanding\cite{bagautdinov2017social, gavrilyuk2020actor},
and is more challenging than single-person action recognition \cite{hu2020progressive, yuan2021spatio} because the final decision depends on interactions among multiple actors over time, often driven by a subset of participants and key moments \cite{ramanathan2016detecting, hu2020progressive}.
This makes it necessary to reason jointly about individual actions, spatial relations, and temporal evolution \cite{ibrahim2016hierarchical, deng2016structure, wu2019learning}.

Early deep learning approaches for GAR aggregated per-person features using pooling or recurrent models,
but such designs often fail to capture structured dependencies between actors.
Recent work emphasizes explicit relational reasoning by modeling interactions through graphs or attention mechanisms \cite{gavrilyuk2020actor}.
Actor Relation Graphs (ARG)\ learn relations between people using graph convolution,
Progressive Relation Learning (PRL) refines semantic relations to emphasize activity-relevant interactions,
and dynamic inference networks further extend this idea by adapting the interaction structure over time.
Across these works, explicitly modeling inter-person relations has repeatedly improved robustness and accuracy in GAR
\cite{wu2019learning,hu2020progressive,yuan2021spatio}. Another line of research highlights that not all actors contribute equally to the group decision.
Key-instance and attention-based methods attempt to identify the most informative persons and frames,
while combining local actor features with global scene context to improve recognition in crowded or complex scenes\cite{li2021groupformer, yuan2021learning}.
Recent spatio-temporal reasoning models integrate global features, relational reasoning, and temporal aggregation
to better capture the structure of group activities.
\cite{ramanathan2016detecting} Recent approaches also explore transformer-based temporal modeling, multimodal fusion,
and skeleton-based representations for GAR\cite{zhou2022composer, yuan2021spatio, li2021groupformer, chappa2023spartan}.
While these methods improve the ability to model long-range dependencies,
many pipelines still rely on per-frame detections or pose estimates whose ordering may change across time.
Maintaining identity consistency across frames is therefore important,
and several skeleton-based GAR methods explicitly introduce tracking or assignment strategies
to stabilize person trajectories before relational reasoning
\cite{li2024skeleton}. In addition, supervision in standard GAR benchmarks is often sparse at the person level.
For example, actor-level action labels are commonly provided only for a designated frame within each clip,
and auxiliary losses are applied at that instant without enforcing temporal consistency.
This can introduce noise when person identities change across frames or when actions evolve over time. In this work, we revisit representation and supervision for group activity recognition.
Instead of treating actor annotations independently across frames, we represent each clip as temporally consistent person trajectories and model interactions using dynamic graphs over tracked individuals.
We introduce \emph{track-aligned sequence supervision}, where auxiliary action labels are applied along trajectories rather than a single frame, enforcing temporal consistency and providing cleaner signals for relational reasoning. The proposed framework integrates sparse interaction modeling, trajectory-level temporal reasoning, and track-aligned supervision.
Despite relying only on pose, geometry, and motion cues, it achieves strong performance on standard benchmarks.

Our contributions are summarized as follows:
\begin{itemize}
\item A person-centric spatio-temporal interaction model based on dynamic graphs over tracked individuals.
\item Track-aligned sequence supervision for temporally consistent role learning.
\item A hierarchical temporal reasoning pipeline capturing both per-person dynamics and clip-level interactions.
\item Competitive performance on standard group activity recognition benchmarks.
\end{itemize}

\section{Method}

\subsection{Problem formulation}

We consider the task of group activity recognition in short video clips centered on an annotated event.
Each clip consists of $T$ consecutive frames containing multiple interacting persons.
Instead of processing the full image stream, we represent each clip as a set of temporally aligned person slots and explicitly model interactions between them.

Let $N$ denote the number of person slots per frame.
Each training sample is represented as a sequence

\[
X = \{ x_i^t \mid t = 1,\dots,T,\; i = 1,\dots,N \},
\]

where $x_i^t$ denotes the feature vector of person $i$ at time $t$.
The goal is to predict a clip-level group activity label $y$ while optionally using auxiliary supervision for individual actions.

\subsection{Person-centric sequence representation}

Each clip is represented as a fixed set of temporally aligned person slots over $T$ frames, forming a consistent input structure even when tracks are partially missing.

For each person $i$ at time $t$, we construct a feature vector composed of geometric, motion, and contextual cues,

\[
x_i^t =
\big[
p_i^t,\;
\Delta p_i^t,\;
b_i^t,\;
\Delta b_i^t,\;
c_i^t,\;
s_i
\big],
\]

where the components encode pose coordinates, pose motion, bounding-box geometry, box motion, and additional contextual information such as object-relative position or side indicators. The exact composition may vary by dataset, but all features are concatenated into a single descriptor.

The resulting descriptor is projected into a latent embedding using a shared encoder. Additional feature streams, including visual appearance features from person crops, are fused with this embedding before interaction modeling.

In addition to individual features, we compute explicit pairwise relation features for each ordered pair $(i,j)$:

\[
r_{ij}^t =
\big[
\Delta x_{ij}^t,\;
d_{ij}^t,\;
\Delta v_{ij}^t,\;
c_{ij}^t,\;
s_{ij}
\big],
\]

where the components encode relative position, distance, relative motion, and contextual relations such as object proximity or side information. These relation features are explicitly provided to the interaction module.

\subsection{Dynamic sparse interaction graph}

At each frame, we model interactions using a directed graph

\[
G_t = (V_t, E_t),
\]

where nodes correspond to persons and edges represent potential interactions.

The graph is constructed dynamically.
For each receiver node $i$, the model scores all other persons $j$ using a learned compatibility function

\[
\alpha_{ij}^t =
\mathrm{softmax}_j
\; f\big(
[h_i^t, h_j^t, r_{ij}^t]
\big),
\]

where $h_i^t$ is the current node embedding.
Only the top-$k$ neighbors with highest scores are retained, resulting in a sparse directed graph.

Messages are computed from sender features and relation features

\[
m_{ij}^t =
g\big(
[h_j^t, r_{ij}^t]
\big),
\]

and aggregated as

\[
m_i^t =
\sum_{j \in \mathcal{N}(i)}
\alpha_{ij}^t m_{ij}^t .
\]

The node state is updated through a residual interaction block

\[
h_i^t
\leftarrow
\mathrm{LN}
\left(
h_i^t +
u([h_i^t, m_i^t])
\right),
\]

where $u(\cdot)$ is a learnable update function and LN denotes normalization.

Two stacked interaction stages are applied at each frame, allowing the model to refine person context beyond one-hop relations.

\subsection{Temporal interaction modeling}

After spatial interaction reasoning, temporal modeling is performed hierarchically.
First, each person trajectory is processed over time.
The resulting representations are then aggregated to form clip-level features.

For each person $i$, the sequence $\{ h_i^t \}_{t=1}^T$ is processed by a recurrent encoder

\[
z_i^t =
\mathrm{GRU}_{\text{person}}
(h_i^t, z_i^{t-1}).
\]

The temporally refined person states are then pooled within each frame using learned attention:

\[
f^t =
\sum_{i=1}^N
\beta_i^t z_i^t,
\qquad
\beta_i^t =
\mathrm{softmax}_i
(w^\top z_i^t).
\]

This produces a frame-level representation $f^t$.

A second recurrent encoder aggregates the frame sequence:

\[
c^t =
\mathrm{GRU}_{\text{frame}}
(f^t, c^{t-1}),
\]

and the final clip representation is the last hidden state

\[
c = c^T.
\]

The clip-level group activity is predicted from the final clip-level representation using a classifier.

\subsection{Track-aligned sequence supervision}

In addition to the group label, the model is trained with auxiliary supervision on individual actions. Instead of using only center-frame annotations, action labels are attached to aligned person trajectories and applied over the entire clip.
Let $a_i^t$ denote the action label of person $i$ at time $t$.
An auxiliary classifier predicts action logits from the temporally refined person states $z_i^t$.
This track-aligned sequence supervision enforces temporal consistency of person roles and improves interaction reasoning.

\subsection{Training objective}

The model is trained with a multi-task objective

\[
\mathcal{L}
=
\mathcal{L}_{\text{group}}
+
\lambda \,
\mathcal{L}_{\text{action}},
\]

where $\mathcal{L}_{\text{group}}$ is the cross-entropy loss for clip-level group activity, and $\mathcal{L}_{\text{action}}$ is the cross-entropy loss for individual actions applied over all labeled person–time pairs. Unlabeled auxiliary positions are masked out during training. The combination of dynamic sparse interaction graphs and track-consistent temporal supervision leads to more stable person representations and improved group activity recognition.

\subsection{Discussion}

The proposed method differs from standard group activity recognition pipelines by
using sparse interaction graphs, explicit temporal modeling of person trajectories,
and track-aligned auxiliary supervision.
These choices improve the modeling of evolving roles and lead to more reliable predictions.

The same architecture is applied to both Volleyball and Collective with minor
changes in feature representation and temporal aggregation.
Volleyball relies on geometric and motion cues with hierarchical temporal modeling,
while Collective additionally uses appearance features and track-level representations. 

\section{Experiments}

\textbf{Datasets. }We evaluate the proposed framework on the Volleyball and Collective datasets,
two standard benchmarks for group activity recognition.

The Volleyball dataset contains short clips centered on team activities,
with annotations for group labels.
The Collective dataset consists of surveillance-style scenes with multiple
pedestrians performing group activities such as walking, waiting,
queueing, and talking. We follow the standard training and testing protocols for both datasets.

\textbf{Evaluation Protocol.} For both Volleyball and Collective, we report clip-level group accuracy, which is the standard metric for group activity recognition. All ablation experiments use the same training setting as the full model.

\textbf{Implementation details. }The model is implemented in PyTorch and trained using AdamW. For Volleyball, the hidden dimension is 192,
training is performed for 43 epochs with batch size 32. For Collective, the hidden dimension is 256, training is performed for 25 epochs with batch size 8. The interaction module uses two graph layers with top-$k=4$ neighbors.
Temporal modeling is implemented using GRU encoders.

\textbf{Comparison with State-of-the-art.} Table~\ref{tab:sota} compares the proposed method with previous approaches
on the Volleyball and Collective datasets.
Our method achieves the best performance on both benchmarks,
obtaining 94.1\% on Volleyball and 95.7\% on Collective.
These results demonstrate the effectiveness of interaction-centric modeling
combined with track-consistent temporal reasoning for group activity recognition.

\begin{table}[htbp]
\centering
\caption{Comparison with prior work on the Volleyball and Collective datasets.}
\label{tab:sota}
\small
\setlength{\tabcolsep}{5pt}
\resizebox{\columnwidth}{!}{%
\begin{tabular}{l c c}
\toprule
Method & Volleyball Group Acc. $\uparrow$ & Collective Group Acc. $\uparrow$ \\
\midrule
PCTDM\cite{yan2018participation}   & 90.3 & 92.2 \\
stagNet\cite{qi2019stagnet} & 89.3 & 89.1 \\
ARG\cite{wu2019learning}     & 91.1 & 92.3 \\
PRL\cite{hu2020progressive}     & 91.4 & 93.8 \\
DIN\cite{yuan2021spatio}     & 93.1 & 95.3 \\
HiGCIN\cite{yan2020higcin}  & 91.4 & 93.0 \\
ST-KI\cite{he2024group}   & 93.7 & 95.6 \\
\midrule
Ours    & \textbf{94.1} & \textbf{95.7} \\
\bottomrule
\end{tabular}%
}
\end{table}

\textbf{Ablation studies.} We evaluate the contribution of the main components of the proposed framework
using the ablation study shown in Table~\ref{tab:ablation}.
The table reports the effect of removing the sparse interaction graph,
explicit relation features, temporal modeling, and auxiliary supervision. The full model achieves the best performance on both datasets.
Removing the sparse interaction graph or relation features leads to a clear
performance drop, showing the importance of explicit interaction reasoning.
Removing temporal modeling significantly degrades results,
highlighting the role of temporal context in group activity recognition.
Finally, removing auxiliary supervision also reduces accuracy,
indicating that track-aligned training helps stabilize the learned representations.

These results confirm that interaction modeling, temporal reasoning,
and auxiliary supervision all contribute to the final performance.

\begin{table}[htbp]
\centering
\caption{Model components ablation study.}
\label{tab:ablation}
\small
\setlength{\tabcolsep}{4pt}
\resizebox{0.95\columnwidth}{!}{%
\begin{tabular}{l c c}
\toprule
Variant & Volleyball Group Acc. & Collective Group Acc. \\
\midrule
Full model               & 0.94 & 0.96 \\
No sparse graph          & 0.93 & 0.90 \\
No relation features     & 0.92 & 0.83 \\
No temporal modeling     & 0.89 & 0.87 \\
No auxiliary supervision & 0.91 & 0.88 \\
\bottomrule
\end{tabular}%
}
\end{table}

\begin{figure}[htbp]
\centering
\includegraphics[width=0.49\linewidth]{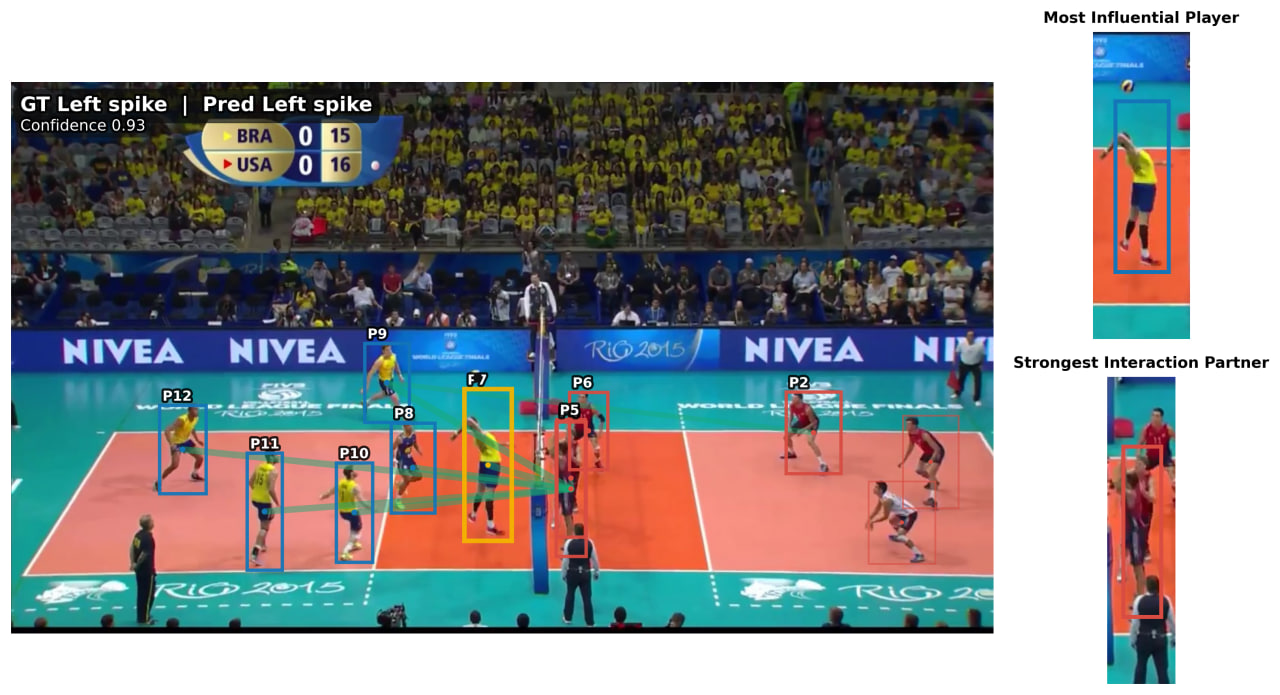}
\includegraphics[width=0.49\linewidth]{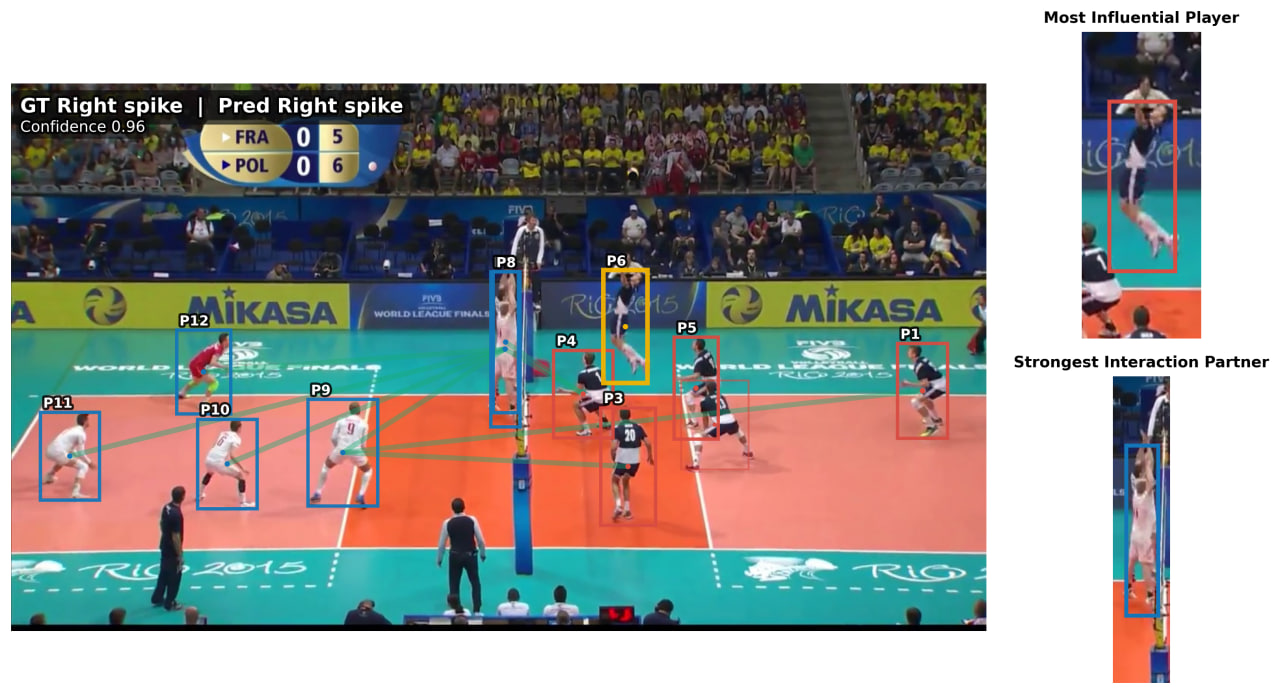}
\caption{Qualitative results on the Volleyball dataset. 
The model highlights the most influential players and their interactions, 
demonstrating how group activity predictions are driven by key instances.}\label{fig:vball}
\end{figure}

\begin{figure}[htbp]
\centering
\includegraphics[width=0.49\linewidth]{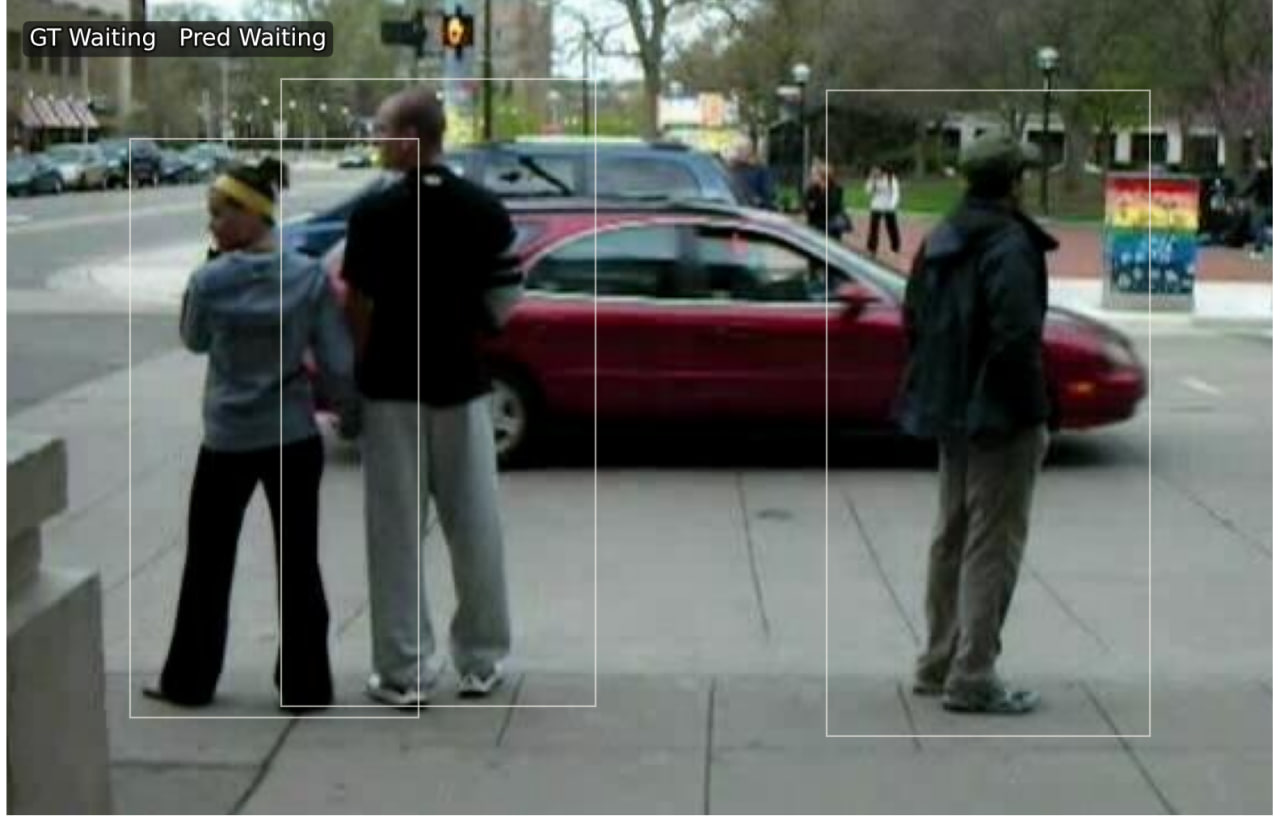}
\includegraphics[width=0.49\linewidth]{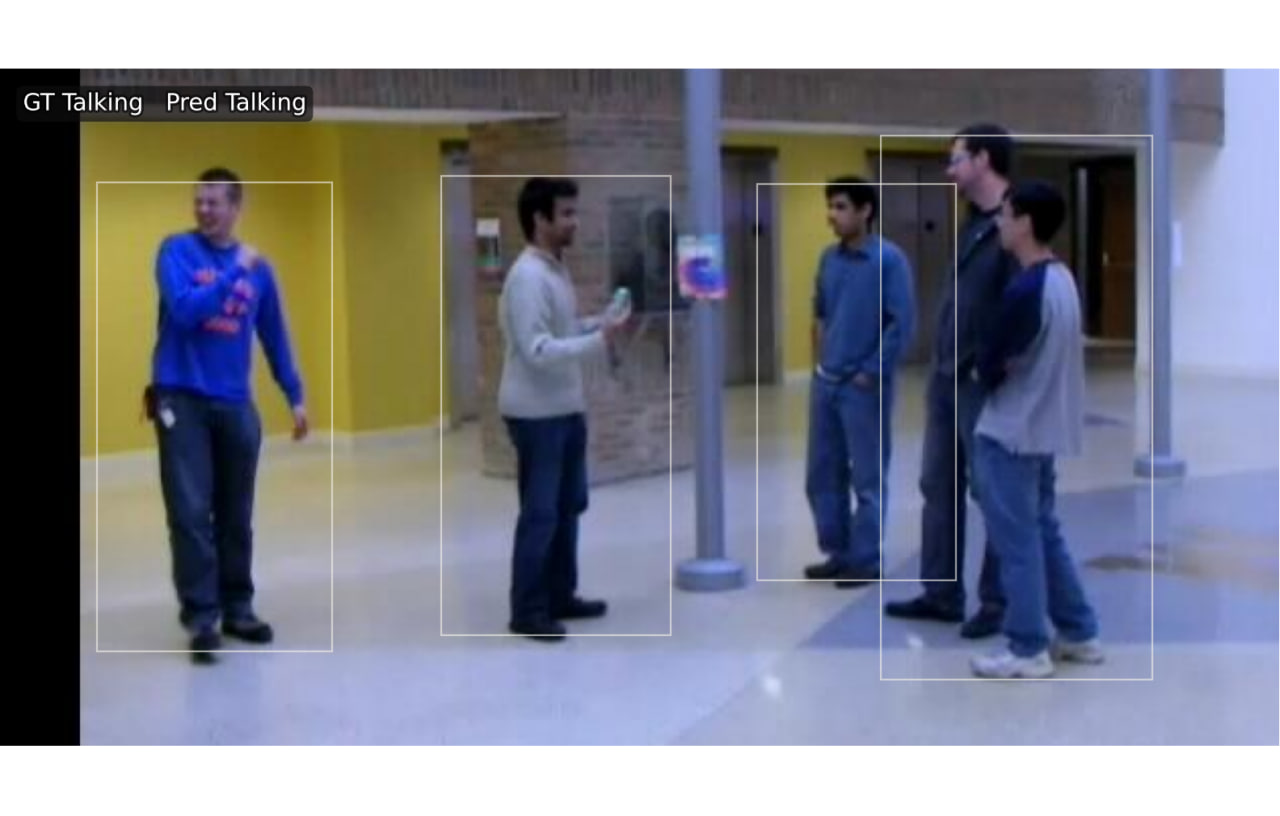}
\caption{Qualitative results on the Collective dataset. 
The model captures interactions between individuals to correctly infer 
group activities in complex multi-person scenes.}\label{fig:collective}
\end{figure}

\textbf{}{Qualitative results. }We present qualitative examples on both datasets to illustrate how the proposed
model captures interactions and predicts group activities in complex
multi-person scenes (see Fig.~\ref{fig:vball} and Fig.~\ref{fig:collective}).

\section{Conclusion}

We presented a track-aligned interaction modeling framework for group activity recognition that combines dynamic sparse interaction graphs, hierarchical temporal modeling, and temporally consistent supervision over person trajectories.
By representing clips through tracked individuals and explicitly modeling their interactions, the proposed method captures structured dependencies between actors while remaining efficient. We introduced track-aligned sequence supervision, which extends auxiliary action labels across trajectories instead of a single frame, improving the stability of role representations and interaction reasoning.
Experiments on the Volleyball and Collective datasets show that each component contributes to the final performance, yielding competitive results. Overall, the findings emphasize the importance of consistent supervision and interaction-centric modeling in group activity recognition.
Future work will explore richer feature representations and longer-range temporal reasoning.

\noindent\textbf{Funding.} This work was supported by TÜBİTAK BİLGEM.
\bibliographystyle{ieeetr}
\bibliography{main}

\end{document}